\documentclass{article}

 \usepackage[dblblindworkshop, final]{neurips_2026}
\workshoptitle{Long Context Foundation Models}

\usepackage[utf8]{inputenc} 
\usepackage[T1]{fontenc}    
\usepackage{hyperref}       
\usepackage{url}            
\usepackage{booktabs}       
\usepackage{amsfonts}       
\usepackage{nicefrac}       
\usepackage{microtype}      
\usepackage[table,dvipsnames]{xcolor}

\usepackage{hyperref}
\usepackage{url}
\usepackage{amssymb}
\usepackage{amsmath}
\usepackage{pifont}
\usepackage{dsfont}
\hypersetup{
    colorlinks=true,
    linkcolor=blue,
    citecolor=blue,
    urlcolor=blue,
    }

\usepackage{array}
\usepackage{multirow}
\usepackage{multicol}
\usepackage{booktabs}
\usepackage{longtable}
\usepackage{paracol}
\usepackage{setspace}
\usepackage[caption=false, font=footnotesize, captionskip=0pt]{subfig}
\usepackage{wrapfig2}
\usepackage[most]{tcolorbox}
\usepackage{listings}
\lstdefinelanguage{json}{
    basicstyle=\normalfont\ttfamily,
    numbers=left,
    numberstyle=\scriptsize,
    stepnumber=1,
    numbersep=8pt,
    showstringspaces=false,
    breaklines=true,
    string=[s]{"}{"},
    stringstyle=\color{blue},
    comment=[l]{:},
    commentstyle=\color{black},
    morestring=[b]',
}
\usepackage{enumitem}
\usepackage{caption}

\tcbset{
    colback=white,
    colframe=black,
    boxrule=0.5pt,
    arc=4pt,
    left=6pt,
    right=6pt,
    top=6pt,
    bottom=6pt
}

\tcbset{
  panelstyle/.style={
    colback      = lightgray!40,   
    colframe     = black!70,       
    colbacktitle = black,          
    fonttitle    = \bfseries,
    title        = {#1},           
    arc          = 4pt,
    boxrule      = 0.6pt,
    top          = 4pt,
    bottom       = 4pt,
    left         = 4pt,
    right        = 4pt,
    titlerule    = 0pt,            
  }
}

\tcbuselibrary{breakable,raster}

\usepackage{algorithm}
\usepackage[noend]{algpseudocode}
\algrenewcommand\algorithmicfunction{}

\newcommand{\bof}{$^{(\text{Bo}5)}$}
\newcommand{\both}{$^{(\text{Bo}3)}$}
\newcommand{\sing}{$^{(\text{sing.})}$}
\newcommand{\boost}[1]{\textcolor{violet}{\,(#1$\%\!\uparrow$)}}
\newcommand{\flats}[1]{\textcolor{darkgray}{\,(#1$\leftrightarrow$)}}
\newcommand{\hz}[1]{\hspace{#1}}

\title{Intervened partial replay for\\ multi-turn agent trajectory repair}

\author{%
  Hanav Modasiya$^{1,*}$\hspace{0.2em} R. Patrick Xian$^{2,3,*}$\hspace{0.5em} Ahmed Alaa$^1$\hspace{2em} Reza Abbasi-Asl$^3$ \\
  \hspace{1em}\text{\{hanavmw13,xrpatrick\}\hz{.5pt}@\hz{.5pt}gmail.com}\hspace{1em} \text{amalaa\hz{.5pt}@\hz{.5pt}berkeley.edu}\hspace{0.5em} \text{reza.abbasiasl\hz{.5pt}@\hz{.5pt}ucsf.edu} \\
  \AND
  $^1$UC Berkeley \, $^2$Northeastern University \, $^3$UC San Francisco\\
  $^*$Equal contribution
}

\begin{document}

\maketitle

\begin{abstract}
The growing presence of AI agents in real-world applications is contrasted by their very limited reliability in task execution, resulting in agent failures that are intrinsically context-dependent and laborious to fix on a case-by-case basis. Failures in multi-turn interactions often occur at long horizons that are hard to foresee at task initiation. To understand and mitigate these failures, we consider measuring agent reliability in multi-turn interactions as life testing and construct local insertion fixes through agent-agent interactions. Inspired by repair mechanisms in conversations and programs, we propose an offline replay method to produce quality instruction interventions using best-of-N sampling, which induce behavioral changes in the agent trajectory leading to repair. Our replay-based approach delegates trajectory intervention to a separate agent, thereby eliminating the cognitive capacity needed for self-initiated repair. Using a single, localized feedback around the failure onset within the agent trajectory, we reduce the inference cost and demonstrate significant performance improvement on existing long-horizon agent tasks without any model capability enhancement, as quantified by the success rate and turn-indexed survival metrics. The results offer insights to designing verbalized controls to shape multiagent interactions that underlie many existing AI agent operations.
\end{abstract}

\section{Introduction}
\begin{wrapfigure}{R}{0.55\textwidth}
    \vspace{-1em}
    \centering
    \includegraphics[width=\linewidth]{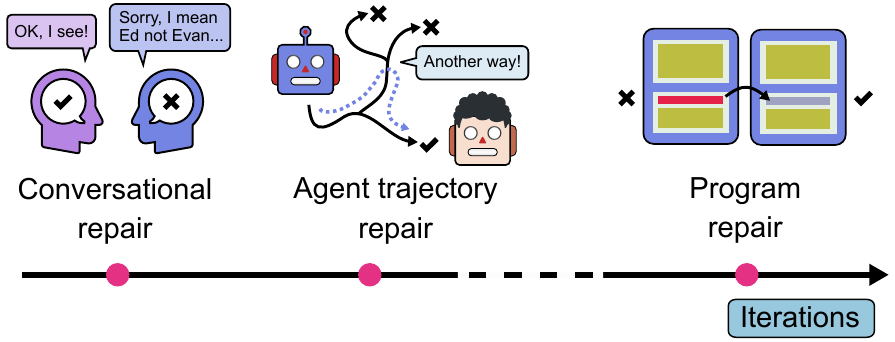}
    \vspace{-0.5em}
    \caption{The repair process for agent trajectories integrates aspects from conversational repair (turn-taking) and program repair (iterative fault localization). The number of interactions increases from left to right.}
    \label{fig:repair}
\end{wrapfigure}

AI agents based on large language models (LLMs) are an essential endpoint for delivering the values of generative AI to specialized software applications. One of the major challenges of these systems is the high failure rate \citep{cemri_why_2025}, leading to compromised reliability. Moreover, the patterns of agent failures depend on the domain and structure of the workflow \citep{song_aegis_2025,ye_replicationbench_2025,gu_medagentaudit_2025}, making their resolution labor-intensive. Long-horizon agent actions that proceed over multiple turns of interactions are important for real-world implementations, such as in customer support \citep{yao_taubench_2025}, medical diagnostics \citep{tu_convai_2025}, and generative coding \citep{jain_multiturn_2025}. Ongoing efforts primarily focus on designing taxonomy-based failure diagnostics and prevention methods \citep{cemri_why_2025,gu_medagentaudit_2025}. In multi-turn interactions, performance degradation is attributed to the limitations of the inherent memory mechanisms of AI systems \citep{maharana_evaluating_2024,laban_lost_2025}, error accumulation and compounding \citep{lin_agentask_2025,cheng_drag_2026}, resulting in long-horizon degradation \citep{kwan_mteval_2024,graf_turnwise_2026}. For typical problems, updating models is not always the most convenient solution because of unanticipated side effects associated with an upgrade \citep{chen_how_2024} and the cost of adjusting other components in an existing pipeline \citep{belcak_small_2025}. Existing research on AI adaptation focuses on model weight finetuning and test-time scaling \citep{xiao_beyond_2024,jiang_adaptation_2025} to accommodate changes in the environment, human needs, and requirements. These techniques still face challenges in multi-turn interactions because of ballooning cost, latency, and unspecific targeting that affects downstream applications. Specifically for agent failure mitigation, two promising classes of approaches are emerging: On one hand, enhancing metacognition can counteract the deficiency in an agent's self-assessment of its past history and uncertainty \citep{steyvers_metacognition_2025,johnson_imagining_2024,liu_metacogagent_2025}; on the other hand, advancing cooperative infrastructure can improve system resilience in out-of-distribution scenarios in long interaction horizons and open-ended environment \citep{chacon-chamorro_cooperative_2025,xian_reliable_2025}. These approaches converge on designing structured guidance to facilitate agents to recover from errors and thereby avert failures.

Driven by these limitations, we consider agent failure mitigation through replay-based repair. Across symbolic systems, repair processes manifest distinctively from fully conversational \citep{albert_repair_2018} to fully programmatic \citep{monperrus_automatic_2018}. Interactions between AI agents straddle both sides (Fig. \ref{fig:repair}), so the design of repair mechanisms may employ the essential elements of both worlds. AI agents are engineered systems so their repair should focus on minimal adjustments to recover desirable behavior.\footnote{Repairable systems are established in engineering practices that concern system lifetime and behavior under internal and external degradations that lead to failures \citep{ascher_repairable_1984}.} The sequential nature of multi-turn interactions \citep{zhang_mtsurvey_2025} indicates that repairing an agent trajectory \textit{in situ} only needs to re-direct a subset of missteps, rather than all steps, to avert failures (termed interruption in \citep{orseau_safely_2016}) while still maintaining the ability to reproduce prior results in a rollback. Attaining these goals leaves room for exploring other avenues for solutions.

\begin{figure}[ht]
    \centering
    \includegraphics[width=1.0\linewidth]{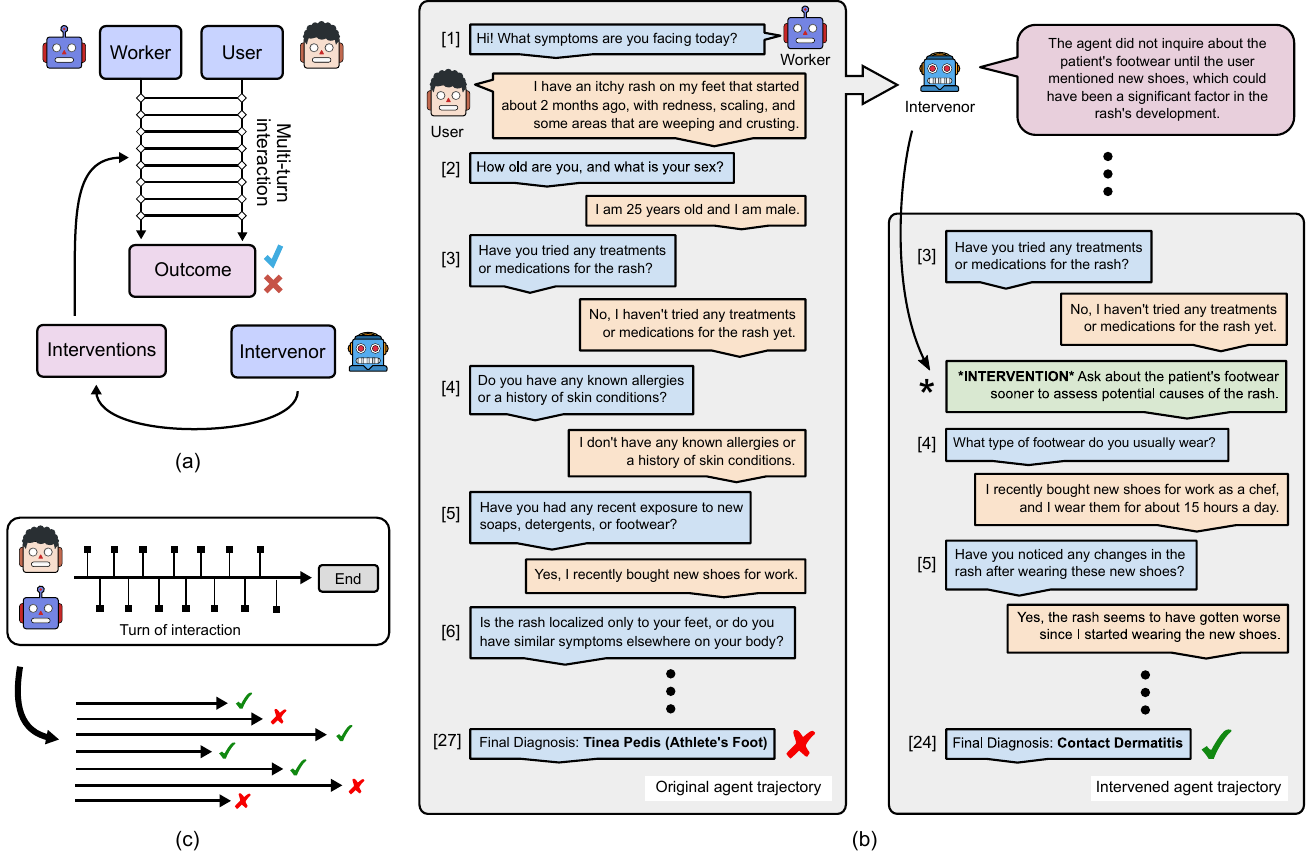}
    \caption{(a) Agent interaction diagram including the worker, user, and intervenor agents. (b) An example to illustrate the effect of an intervention that leads to performance repair in the agent trajectory. (c) Life test of multi-turn systems with binary outcome signals.}
    \label{fig:failure_event}
    \vspace{-0.5em}
\end{figure}

In the present work, we quantitatively study the benefits of local interventions in long-horizon agent actions ($>$10--20 turns of interactions). We consider failure monitoring in an agent trajectory as life testing \citep{epstein_truncated_1954}, which anchors the reliability assessment and enhancement challenge within repeated evaluations \citep{ascher_repairable_1984,lawless_lifedata_2002} (Sec. \ref{subsec:lt}). Inspired by insertion repair \citep{wilkinson_insertion_2011,albert_repair_2018} in communications and third-party processes in organizations \citep{french_orgdev_1999}, we introduce an intervention initiator (i.e., \textit{intervenor}) external to the agentic system to induce trajectory repair. The design of our method (Sec. \ref{subsec:ipr}), intervened partial replay (IPR), also incorporates elements of turn-taking and fault localization in repair processes (Fig. \ref{fig:repair}), which leaves a small inference footprint (Sec. \ref{subsec:inf_scaling}) in the main agents handling the task completion since the thinking processes from self-initiated reflections are sourced externally \citep{bouzenia_repairagent_2025}. Our main contributions include: (1) the formulation of turn-indexed life test for LLM agents to study their reliability in multi-turn interactions; (2) development of a best-of-N (BoN) sampling algorithm for agent trajectory repair that identifies potential interventions favorable to enhancing the reliability of multi-turn interactions; (3) event-based analysis of agent failures for quantifying the effects of instruction interventions.

\section{Related works}

\paragraph{Structured multiagent interactions} Agent-agent communication \citep{chen_five_2026} is a key paradigm in facilitating multiagent collaboration \citep{feng_when_2025} for LLM agents. Structured interactions among agents are generally engineered according to a protocol that stipulates role-playing and turn-taking. Examples for LLM agent interaction protocols include the sequential order in multiagent debate \citep{du_improving_2024} or execution and aggregation patterns in decentralized agent workflows. In either case, the structured multiagent interactions benefit from role differentiation among the agents in a team or organizational setting. Agent communications can be improved through protocol pruning \citep{li_improving_mad_2024,zhang_cut_2025}, which reduces unnecessary inputs and interference from specific participants in the interactions.

\paragraph{Agent failures and reliability} Production-level AI agents face significant challenges with high failure rates coupled with system complexity and scale \citep{pan_measuring_2025,kim_scaling_2025}. The challenges in making AI agents reliable take on different layers of meaning \citep{rabanser_towards_2026}. For repeated agent actions such as tool use, reliability can be realized through robustness certification against environmental perturbations \citep{yeon_quantifying_2025}. For multiagent interactions, reliability can be enhanced through tooling infrastructure or behavioral science such as using a separate LLM agent to provide feedback \citep{kirstein_whats_2025,chakraborty_feedback_2025} in the course of interactions.

\paragraph{Inference-time improvement} Inference-time scaling based on refinement allows models to improve their generation through meta-generators that iterate over preliminarily generated responses \citep{didolkar_metacognitive_2024,jian_language_2025}, inspired by metacognitive monitoring in human problem-solving \citep{flavell_metacognitive_1976}. This class of approaches can be carried out by the model (or agent) alone within the entire context window or through external memory infrastructure that stores the past history of intermediate results. Inference-time scaling has been shown to improve adversarial robustness \citep{zaremba_trading_2025} and general capabilities \citep{kamoi_when_2024}. The main class of approaches uses self-correction but they suffers from self-bias \citep{xu_pride_2024}. The other class of methods employs an external critic to evaluate intermediate results to provide signals for refining the responses \citep{estornell_acc-collab_2025,dong_enhancing_2025,tang_lm_2025}. These approaches are generally limited to tasks requiring single-turn interactions. Their extensions to long-horizon, multi-turn tasks remain underexplored.

\section{Intervened replay for multi-turn reliability}

\subsection{Life test for multi-turn reliability}
\label{subsec:lt}
\paragraph{Turn-indexed life test} Life tests (LTs) assess the distribution of persistent system operation before failure occurs \citep{epstein_truncated_1954,lawless_lifedata_2002}. We model failure occurrences in multi-turn interactions as discrete events to assess system reliability \citep{thompson_foundations_1981}. We define a \textit{turn-indexed LT} using the turn of interaction to parametrize time since it is a natural choice for multi-turn conversations \citep{sacks_simplest_1974}. In this setting, the test yields data $\mathcal{D} = \{(T_i, S_i)_{i=1}^{|\mathcal{D}|}\}$ with the total number of turns $T_i$ and a success/failure ($S_i =$ 1 or 0) record for each tested example.

\paragraph{Reliability quantification} We reinterpret the corresponding metric for reliability modeling \citep{ascher_repairable_1984} as the mean turn to failure (MTTF), which is an outcome-based population average over all test cases associated with a task. For turn-indexed life test, we can empirically reconstruct time-bounded MTTF through the reliability function (aka. survival function), $R(t)$, by
\begin{equation}
    \text{MTTF}(T_-, T_+) = \sum_{T_- < T \leq T_+} R(T), \qquad T_+ > T_{\max}= \max\{T_i\}_{i=1}^{|\mathcal{D}|}
    \label{eq:mttf}
\end{equation}
The sum over turn indices runs from the start of the interaction $T_-$ (e.g.,  $T_- \geqslant 0$) to a designated endpoint $T_+$ that exceeds all task completion requirements ($T_{\max}$). $R(T)$ represents the marginal probability of no failure (i.e., survival) until the $T$th turn of interaction. In a life test, $R(T)$ is generally estimated from empirical data \citep{epstein_truncated_1954,lawless_lifedata_2002}, which we also adopt in this work. As shown in Fig. \ref{fig:failure_event}c, in multi-turn interactions between two agents, failures don't necessarily lead to immediate termination of subsequent actions because their influence is assessed at the end of the interaction.

\paragraph{Def. 1 Reliable multi-turn system} \textit{Given the upper turn limit for the interactions $T_+$ according to design constraints (e.g., context limit, timeout, cost), and the intended task $i$ requires $T_i$ turns (or steps) to complete ($T_i < T_+$). The agentic system is considered reliable for all tasks, $\{i=1,...,|\mathcal{D}|\}$, if the MTTF of interactions satisfies MTTF $> T_{\max}$ (Eq. \ref{eq:mttf}). Two multi-turn systems (i.e., built with different models or hyperparameters) can compare reliability through their respective MTTF metrics.}

The MTTF in Def. 1 may be estimated through an agent testing protocol, which has a (practical) design limit $T_+$ defined by utility or cost. For example, $T_{+} = 10$ is used in \citep{deshpande_multichallenge_2025} for multiple task domains; $T_{+} = 20$ is used in \citep{ferber_towards_2026} for evaluating medical agents.
\begin{algorithm}[H]
\caption{Best-of-N intervened partial replay (BoNIPR).}
\textbf{Inputs}: $N$ trials, upper turn limit $T_+$, transcript $C_{[1:T]}$ with $T$ turns of interaction.\\
\textbf{Outputs}: Best intervention for the task. None if unsuccessful after all attempts.\vspace{2pt}
\hrule
\setstretch{1.2}
\begin{algorithmic}[1]
\Function{BoNIPR}{$N$, $T_{+}$, $C_{[1:T]}$}
\State $\mathcal{E} \gets$ \textsc{TraceError}($N$, $C_{[1:T]}$) \Comment{\textcolor{gray}{Obtain error set $\mathcal{E} = \{(T_k, \varepsilon_k)\}_{k=1}^N$ from transcript}}
\State $\{v_{k}\}_{k=1}^N \sim P_{\theta_{\text{intervenor}}}|\,\{\varepsilon_k\}_{k=1}^N$ \Comment{\textcolor{gray}{Generate interventions based on error set information}}
\For{$k \gets 1$ to $N$} \Comment{\textcolor{gray}{Iterate over candidate interventions}}
\State $T \gets T_k$, $v \leftarrow v_{k}$
\While{$T < T_+$}
    \State $b_{T}^{\prime}, a_{T}^{\prime} \sim P_{\theta_{\text{user}}}^{[1:T]}| v, P_{\theta_{\text{worker}}}^{[1:T]}|v$ \Comment{\textcolor{gray}{Continue subsequent interactions}}
    \State $T \leftarrow T + 1$
\EndWhile
\If{$S(y, y^*) \leftarrow$ 1} \Comment{\textcolor{gray}{Check if task completion is successful}}
    \State \Return $T_k$, $v_k$
\EndIf
\EndFor
\vspace{2pt}
\EndFunction
\end{algorithmic}
\label{alg:sbi}
\end{algorithm}

\subsection{Intervened partial replay}
\label{subsec:ipr}
\paragraph{Failure assumptions and intervention design} In this work, we use \textit{instruction interventions} (i.e., instruction-based behavioral intervention) to refer to context-specific instructions used to alter agent trajectory and prevent policy violations (Algorithm \ref{alg:sbi}). For a single agent task carried out step-by-step, it is assumed that (\textbf{A1}) the task failure (assessed at the outcome in Fig. \ref{fig:failure_event}) of an agent has a discrete temporal onset in its trajectory, referred to as failure points. (\textbf{A2}) There can be multiple independent failure points in a single trajectory that result in a task failure. (\textbf{A3}) Failure points that emerge at $T_{\varepsilon}$ affect subsequent steps ($T > T_{\varepsilon}$) in the multi-turn interaction due to the negative consequences (i.e., accumulation and compounding) of error conditioning \citep{cheng_drag_2026}. Therefore, the instruction intervention acts as an ex-ante reminder to the agent to prevent the onset of failure. 

\paragraph{Def 2. Intervention strategy} \textit{The task-dependent policy for an agent to interrupt and alter the trajectory of another's course of interaction towards a goal is an intervention strategy.}

Our focus here is on intervention strategies in dyadic multi-turn interactions carried out in sequence. For interaction between agents, we use the shorthand $a$ and $b$ to represent sequences of think-act-observe cycles. This notation system is generic and not affected by the specific implementation of the LLM agent. Using the shorthand notation $[b_j, a_j]_{j\leq n}$ = ($b_n, a_n$), ($b_{n-1}, a_{n-1}$), ..., ($b_1, a_1$), we explicitly construct the likelihood function for dyadic interactions between autoregressive language models \citep{estornell_multillm_2024}. When the instruction intervention ($v_k$) is introduced at the $k$th turn, then the conditional probability of the multi-turn system at the $T$th turn ($T \geqslant k$) is
\begin{equation}
    P_{\theta}^{[1:T]}|v_k = \underset{\text{after intervention}}{\underline{\prod_{i=k}^T P_{\theta}((b_i, a_i)|[b_j, a_j]_{k\leq j\leq i-1}, v_k, [b_j, a_j]_{j\leq k-1})}}\cdot\underset{\text{before intervention}}{\underline{\prod_{i=1}^{k-1} P_{\theta}((b_{i}, a_{i}) | [b_j, a_j]_{j\leq i-1})}}.
    \label{eq:intv}
\end{equation}

\paragraph{Best-of-N trajectory repair} For an intervention strategy implemented according to Eq. \ref{eq:intv}, the intervention ($v_k$) affects all the follow-up interactions between the two agents. Given this formulation, the best-of-N intervention within the proposal set $K = \{1, 2, ..., N\}$ amounts to the following
\begin{equation}
    v_{\text{BoN}} = \underset{k \in K}{\text{argmax}}\,\mathds{1}_{S(y, y^*)}\left\{y\sim P_{\theta_{\text{worker}}}^{[1:T_h]}|v_k\right\},
    \label{eq:bon}
\end{equation}
where $S$ is a binary performance metric or evaluator that compares the outcome of the agent actions with the desired outcome ($y^*$). The interaction horizon ends at $T_h$.

\subsection{Inference scaling analysis}
\label{subsec:inf_scaling}
In the following analysis, $T_{h}$ indicates the total turn of interactions as in Eq. \ref{eq:bon}. In multiagent debate with $m$ participating agents ($m \geqslant 2$ in a debate), the number of model calls for a single invocation of debate is $\sim m T_h$, so $N$ invocations lead to $N_{\text{call}} = O(mN T_h)$ \citep{kim_scaling_2025}. A prior study of multi-turn BoN sampling used for few-turn ($T_{h} \leqslant$ 5) code generation \citep{jain_multiturn_2025} requires repeatedly rolling out entire trajectories (i.e., full reroll) but doesn't consider the inherent reliability of the system. For yet longer interactions in complex, multi-step tasks, these approaches lead to large inference-scaling overhead.

For the BoNIPR approach (Algorithm \ref{alg:sbi}), the intervenor agent is enacted only once for every complete multi-turn interaction between the worker and user agents. The intervenor agent can use tools to investigate the failure subject to a limited number of calls. Therefore, this step requires a constant number ($c$) of model calls. Assuming that $T_h >$ MTTF, for each IPR procedure, up to $N$ additional interactions are needed for the system to recover from failure, we therefore need a total of
\begin{equation}
    N_{\text{call}} = c + \text{MTTF}\cdot m + N\cdot m\cdot(T_h - \text{MTTF}) = O(Nm(T_h - \text{MTTF})) \sim O(m T_h).
    \label{eq:ncall}
\end{equation}
The last step has $T_h - \text{MTTF} = \alpha T_h$, with $\alpha \in (0, 1)$. Consider MTTF as a design constant, then $N$ in BoN sampling can be chosen such that $N\alpha \sim \text{const}$, which leads to $N_{\text{call}} = O(m T_h)$.

\section{Evaluating intervened partial replay}
\subsection{Evaluation settings}

\paragraph{Agent models and implementation} The worker agent is implemented as ReAct-type tool-use agents \citep{yao_react_2023}, while the user agent is passive (i.e., only performs the information exchange). This design is generic and compatible with many use cases of LLM agents. The implementation of agents uses mini-versions of OpenAI GPT-4 and GPT-5 model families (GPT-4o-mini, GPT-4.1-mini, GPT-5-mini, and GPT-5.4-mini) as well as open-weight models from DeepSeek (DeepSeek-V3.2), Mistral (Mistral-Large-3) and Meta AI (Llama-3.3 and Llama-4) as the base model (full model versions in Appendix \ref{app:model_info}). The construction of BoN interventions follows Algorithm \ref{alg:sbi}. The transcript analysis tool \citep{meng_docent_2025} uses another designated model which requires fast inference, we chose GPT-4o-mini and Llama-4-Maverick for the agentic system built from proprietary and open-weight models, respectively. During execution, the base model of the user agent is set to have a temperature of one to simulate user variability \citep{yao_taubench_2025}, while the temperature for the worker agent is set to zero.

\paragraph{Multi-turn datasets} We evaluated our algorithm using the $\tau$-bench \citep{yao_taubench_2025} and CRAFT-MD \citep{johri_evaluation_2025}, where the multiagent interactions are both constructed between the corresponding worker and user agents\footnote{For $\tau$-bench, the user agent simulates a customer seeking commercial services. For CRAFT-MD, the user agent simulates a patient seeking medical diagnosis.}. The $\tau$-bench contains simulated realistic customer service interactions in airline (50 examples) and retail (115 examples) settings. The expected outcome is that the worker agent correctly modifies the corresponding user information in a custom-built database. $S(y, y^*)$ in Eq. \ref{eq:bon} here is hash string comparison. From CRAFT-MD, we chose the subsets on infectious diseases (214 examples) and neurology (137 examples) for cost-effective demonstration. They are transcribed from the US Medical Licensing Examination into a multi-turn interaction format \citep{johri_evaluation_2025}. The length of interactions between the worker and user agent is generally at 10 turns or more for both datasets. $S(y, y^*)$ for this dataset is executed by an LLM judge \citep{li_llmjudges_2024} constructed with the same model as the worker.

\subsection{Trajectory repair procedure}
\begin{figure}[htb!]
    \centering
    \includegraphics[width=0.78\linewidth]{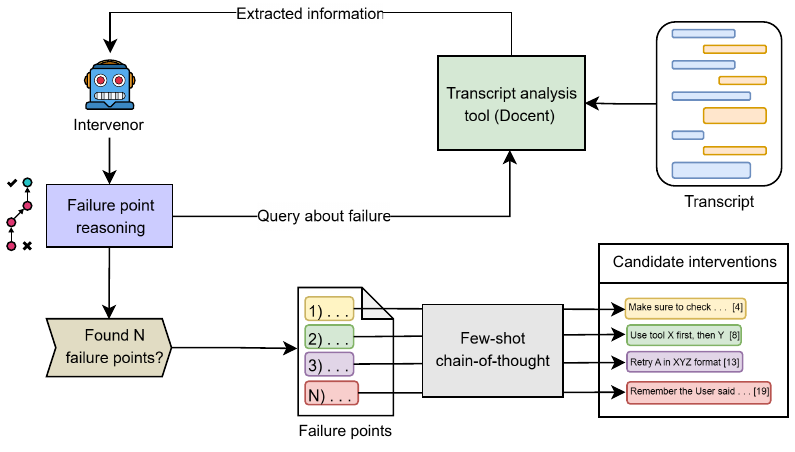}
    \caption{Schematic of trajectory analysis for identifying agent failure points and generating intervention proposals. The failure points are identified through interactions between the intervenor and the transcript analysis tools (Transluce Docent). The candidate interventions are constructed with the aim to fix the corresponding failure points.}
    \label{fig:traj_analysis}
    \vspace{-1em}
\end{figure}
The trajectory repair framework targets the worker agent for failure mitigation. It consists of an intervenor agent and external tools as a separate component (Fig. \ref{fig:failure_event}a) to the existing two-agent system (worker and user). The intervenor agent can access Transluce Docent tools \citep{meng_docent_2025} for analysis of the multi-turn conversation history (i.e., transcript) between the worker and user agents (see Fig. \ref{fig:traj_analysis}).
\begin{itemize}[leftmargin=2em]
\item[(1)] \textbf{Failure identification.} When reasoning about the failure points, the intervenor agent backtraces the error iteratively from the outcome of the trajectory with the help of the transcript analysis tools. This step produces the summary of failure (\texttt{failure-brief}), which contains a brief description of the failure, and the turn index of failure source (\texttt{failure-id}), which indicates the location of failure. This step functions as the \texttt{TraceError} function in Algorithm \ref{alg:sbi}. The prompt patterns are explained in Appendix \ref{app:prompts}.
\item[(2)] \textbf{Intervention generation.} For each identified failure point, the intervenor agent generates candidate instruction interventions in fixed formats such as ``Do X instead of Y'' or ``Remember to do Z'', etc. In our implementation, along with each failure summary and location in the previous step, the intervenor agent generates candidate intervention text (\texttt{intervention-text}) to correct the problem. In Algorithm \ref{alg:sbi}, this amounts to obtaining $\{(T_k, v_{k})\}_{k=1}^N$ through the intervenor $P_{\theta_{\text{intervenor}}}$ that iteratively uses the tool. The procedure terminates when a sufficient number of failure points are identified according to specification in the BoN sampling.
\item[(3)] \textbf{Repair induction.} Inserting the instruction intervention into the suggested location in the transcript initiates the repair. The intervention text is communicated as an extra system prompt to the worker agent to enforce its compliant action. The remainder of the user-worker agent interaction is resumed as indicated in Algorithm \ref{alg:sbi} and illustrated in Fig. \ref{fig:failure_event}b.
\end{itemize}

For the illustration of steps (1)-(2), an example of the failure point reasoning trajectory that produces the triplets (\texttt{failure-brief}, \texttt{failure-id},\texttt{intervention-text}) is provided in Appendix \ref{app:intervenoragentexample}.

\subsection{Quantitative metrics}

\paragraph{Reliability estimation} We reconstruct the reliability function using Kaplan-Meier estimation \citep{akritas_nonparametric_2004}, a nonparametric approach computed with the cumulative product of the remaining fraction of samples (i.e., agents with unfinished task execution). The observation period starts from the first turn of interaction for all samples and the signal of the occurrence of failure is emitted at the end of the multi-turn interaction. We treat the agent trajectory data from turn-indexed LT as generally right-censored \citep{lagakos_general_1979,lawless_lifedata_2002} to account for the different lengths of multi-turn interactions among the samples. The estimated reliability at the $T$th turn is $R(T) = \prod_{i\leq T}\left(1 - \frac{d_{i}}{n_i}\right)$, where $d_i$ is the number of failed trajectories, and $n_i$ the total number of unterminated trajectories, both of which are assessed at the $i$th turn. The agents that failed before the $i$th turn are taken out of the counts for $n_i$.

\paragraph{Performance metrics} We assess the changes of an agent trajectory subject to instruction intervention along different dimensions. In our work, this is reflected directly in the relative performance gain ($\gamma$) from introducing the intervenor into the system, calculated using the success rate ($SR$) of agent trajectory before ($SR_{\text{orig}}$) and after ($SR_{\text{iv}}$) the introduction of the intervention, $\gamma =(SR_{\text{iv}} - SR_{\text{orig}}) / SR_{\text{orig}}$. Another important metric is MTTF, which is calculated using the estimated reliability according to Eq. \ref{eq:mttf}. In addition, the pass@$N$ SR metric is also used for quantifying performance scaling.

\begin{figure}[htbp]
\centering
\begin{minipage}[t]{0.55\textwidth}
\vspace{0pt}
\centering
\captionsetup{type=table}
\caption{Performance of various multiagent systems built from \textbf{proprietary models}. Results are divided into single runs (sing., brown block) and the best-of-N (Bo5 for $N=5$, blue block) settings. Baselines (None) includes no intervenor. The success rate (\%) in black are followed by their relative change ($\gamma$) in brackets in comparison with the baseline (no interventions).}
\label{tab:success_rate_tau}
\setstretch{1.2}
\footnotesize
\addtolength{\tabcolsep}{-0.5em}
\begin{tabular}{cccc@{}}
\toprule
\multirow{2}{*}{\parbox{1.5cm}{\setstretch{1.2}\centering\bf\hspace{-1pt}Worker\newline \& User}} & \multirow{2}{*}{\parbox{2.cm}{\setstretch{1.2}\centering\bf Intervenor}} & \multirow{2}{*}{\parbox{1.8cm}{\setstretch{1.2}\centering\bf $\tau$-bench\\airline}} & \multirow{2}{*}{\parbox{1.8cm}{\setstretch{1.2}\centering\bf $\tau$-bench\\retail}} \\
& & & \\
\midrule
\cellcolor{brown!20} & None & 20.0 & 17.4 \\ 
\cellcolor{brown!20} & None (Reflexion) & 30.0\boost{50.0} & 31.3\boost{79.9} \\
\cellcolor{brown!20} & GPT-4o-mini\sing & 30.0\boost{50.0} & 29.6\boost{70.1} \\
\multirow{-4}{*}{\parbox{1.5cm}{\centering (Single trials)}} \cellcolor{brown!20} & GPT-5-mini\sing & \textbf{32.0}\boost{60.0} & \textbf{32.2}\boost{85.1} \\
\cline{2-4}
\multirow{-2}{*}{\parbox{1.6cm}{\centering \colorbox{gray!5!white!90}{GPT-4o-mini}}} \cellcolor{blue!10} & None (Full RR) & 38.0\boost{90.0} & 46.1\boost{165} \\
\cellcolor{blue!10} & None (Partial RR) & 44.0\boost{120} & \textbf{49.1}\boost{182} \\
\cellcolor{blue!10} & GPT-4o-mini\bof & 50.0\boost{150} & 46.1\boost{165} \\
\cellcolor{blue!10}\multirow{-4}{*}{\parbox{1.5cm}{\centering (Best-of-5)}} & GPT-5-mini\bof & \textbf{52.0}\boost{160} & 45.2\boost{160} \\
\midrule
\cellcolor{brown!20} & None & 42.0 & 35.7 \\ 
\cellcolor{brown!20} & None (Reflexion) & 42.0\flats & 43.5\boost{21.8} \\
\multirow{-3}{*}{\parbox{1.5cm}{\centering (Single trials)}} \cellcolor{brown!20} & GPT-5-mini\sing & \textbf{56.0}\boost{33.3} & \textbf{50.4}\boost{41.2} \\
\cline{2-4}
\multirow{-2}{*}{\parbox{1.6cm}{\centering \colorbox{gray!5!white!90}{GPT-4.1-mini}}} \cellcolor{blue!10} & None (Full RR) & 62.0\boost{47.6} & 68.7\boost{92.4} \\
\cellcolor{blue!10} & None (Partial RR) & 58.0\boost{38.1} & 63.5\boost{77.9} \\
\multirow{-3}{*}{\parbox{1.5cm}{\centering (Best-of-5)}} \cellcolor{blue!10}& GPT-5-mini\bof & \textbf{70.0}\boost{66.7} & \textbf{71.3}\boost{99.7} \\
\midrule
\cellcolor{brown!20} & None & 31.0 & 50.4 \\
\cellcolor{brown!20} & None (Reflexion) & 52.0\boost{67.7} & \textbf{73.0}\boost{44.8} \\
\cellcolor{brown!20} & GPT-4o-mini\sing & \textbf{54.0}\boost{74.2} & 64.3\boost{27.6}\\
\multirow{-4}{*}{\parbox{1.5cm}{\centering (Single trials)}} \cellcolor{brown!20} & GPT-5-mini\sing & 44.0\boost{41.9} & 66.1\boost{31.1} \\
\cline{2-4}
\multirow{-2}{*}{\parbox{1.6cm}{\centering \colorbox{gray!5!white!90}{GPT-5-mini}}} \cellcolor{blue!10} & None (Full RR) & \textbf{72.0}\boost{132} & 80.0\boost{58.7} \\
\cellcolor{blue!10} & None (Partial RR) & 64.0\boost{106} & 76.5\boost{51.8} \\
\cellcolor{blue!10}& GPT-4o-mini\bof & 60.0\boost{93.5} & \textbf{81.7}\boost{62.1} \\
\multirow{-4}{*}{\parbox{1.5cm}{\centering (Best-of-5)}} \cellcolor{blue!10} & GPT-5-mini\bof & 54.0\boost{74.2} & \textbf{81.7}\boost{62.1} \\ 
\bottomrule
\end{tabular}
\end{minipage}
\hfill
\begin{minipage}[t]{0.4\textwidth}
\vspace{0pt}
\centering
\subfloat[]{
\includegraphics[width=0.85\linewidth]{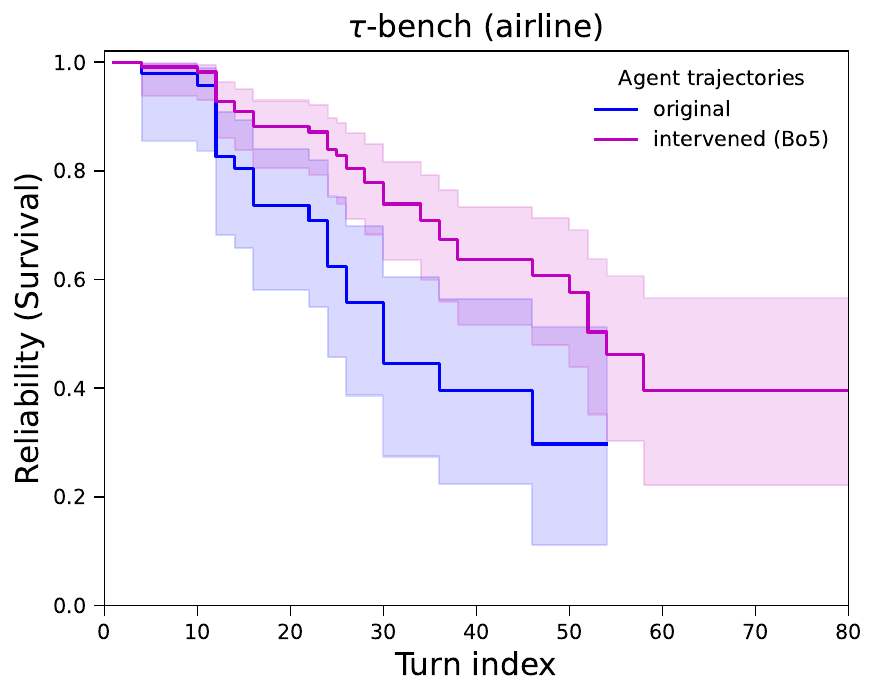}
}\\
\subfloat[]{
\includegraphics[width=0.85\linewidth]{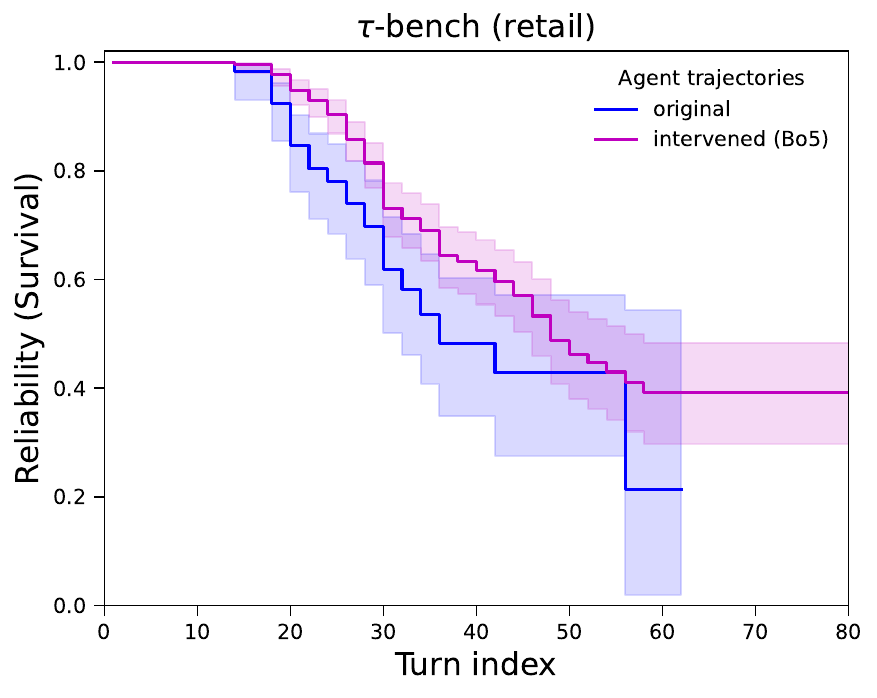}
}
\captionsetup{type=figure}
\caption{Estimation of turn-indexed reliability in multi-turn agent interactions. Results for the $\tau$-bench dataset are shown separately for (a) airline and (b) retail tasks. The intervened trajectories come from best-of-5 (Bo5) sampling, each with a different intervention. In both (a) and (b), the worker and user agents are both constructed with GPT-4.1-mini, and the intervenor with GPT-5-mini. The confidence band is calculated with the Greenwood formula \citep{borgan_note_1990}.}
\label{fig:surv_km}
\end{minipage}
\vspace{-1em}
\end{figure}


\section{Results and analysis}
\label{sec:results}

\paragraph{Quantifying agent failure mitigation} On both $\tau$-bench (Tables \ref{tab:success_rate_tau}-\ref{tab:success_openw}) and CRAFT-MD (Tables \ref{tab:success_openw} and \ref{tab:success_rate_md}) datasets, inclusion of the behavior repair framework leads to considerable performance improvement across distinct categories of specialty tasks. To accommodate the larger number of samples in the biomedical tasks, we reduced the cost by using $N = 3$ in BoNIPR (Algorithm \ref{alg:sbi}) for proprietary models. The effectiveness of failure mitigation from including an intervention in the multi-turn interaction is assessed by the performance gain. We found that\\
\vspace{-2em}
\begin{wrapfigure}[16]{r}{0.45\textwidth}
  \begin{center}
    \includegraphics[width=0.42\textwidth]{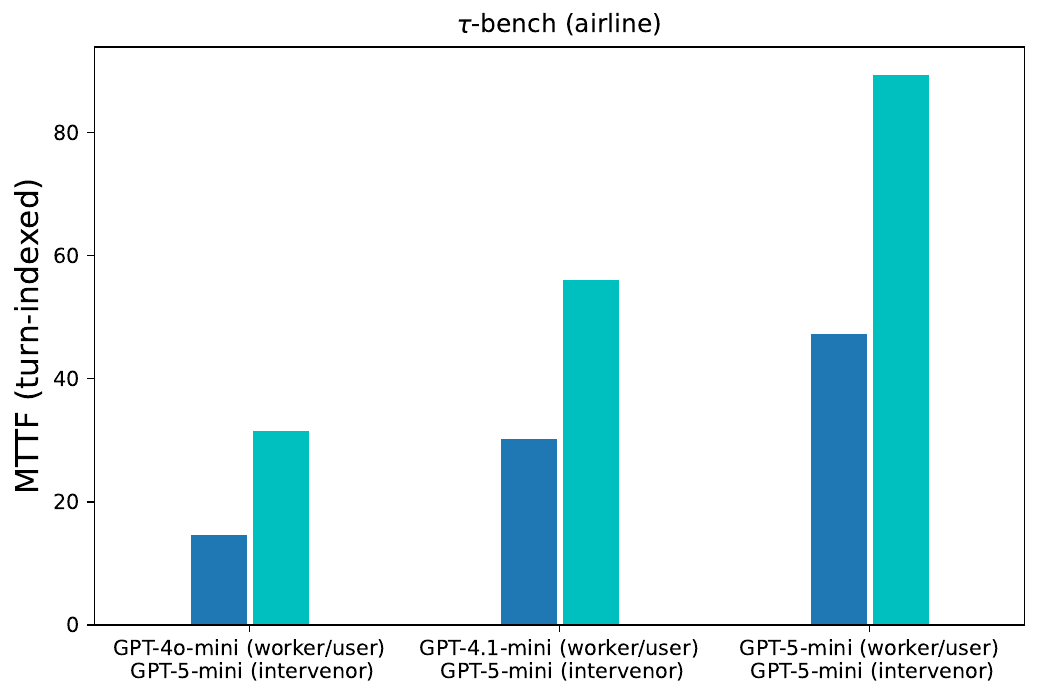}
  \end{center}
  \caption{Reconstructed MTTFs for agentic systems built with different base models before (blue) and after (cyan) IPR.}
\end{wrapfigure}
\begin{itemize}[leftmargin=2em]
    \item[(1)] Having a custom instruction intervention can boost the performance at both the single trial and BoN level. At the single-trial level, we compared the IPR approach with self-reflection (Reflexion), in which the corrective behavior is self-initiated. At the BoN level ($N = 5$ in Table \ref{tab:success_rate_tau}), we compared the BoNIPR approach with full and partial rerolls (RRs) of the agent trajectory using the same number of trials. Partial RRs use the same failure points identified by the intervenor but without the instruction intervention. The effect cannot be fully replicated by rerolling partial trajectories (which also requires first identifying the potential failure points).    
    \item[(2)] Selection of the LLM for constructing the intervenor agent can lead to a marginal benefit in performance. This indicates that changing the base model of the intervenor agent is a separate route for performance tuning without modifying the worker/user agents. Although some of the models exhibit strong self-reflective capabilities, which is visible in their high performance gain with Reflexion, the majority of worker agents paired with an appropriate intervenor see a greater boost in success rate. 
\end{itemize}

\begin{table}[htbp]
\vspace{-0.5em}
\caption{Performance of various multiagent systems built from \textbf{open-weight models}. Results are structured the same way as in Table \ref{tab:success_rate_tau}.}
\label{tab:success_openw}
\centering
\setstretch{1.2}
\footnotesize
\vspace{1em}
\begin{tabular}{ccccc@{}}
\toprule
\multirow{2}{*}{\parbox{1.5cm}{\setstretch{1.2}\centering\bf\hspace{-1pt}Worker\newline \& User}} & \multirow{2}{*}{\parbox{2.cm}{\setstretch{1.2}\centering\bf Intervenor}} & \multirow{2}{*}{\parbox{1.8cm}{\setstretch{1.2}\centering\bf $\tau$-bench\\airline}} & \multirow{2}{*}{\parbox{1.8cm}{\setstretch{1.2}\centering\bf $\tau$-bench\\retail}} & \multirow{2}{*}{\parbox{2.7cm}{\setstretch{1.2}\centering\bf CRAFT-MD\\infectious diseases}} \\
& & & & \\
\midrule
\cellcolor{brown!20} & None & 48.0 & 49.6 & 27.0 \\
\cellcolor{brown!20} & None (Reflexion) & \textbf{64.0}\boost{33.3} & \textbf{68.7}\boost{38.6} & 40.9\boost{51.4} \\
\cellcolor{brown!20} & DeepSeek-V3.2\sing & 62.0\boost{29.2} & 64.3\boost{29.8} & 38.0\boost{40.5} \\
\cellcolor{brown!20} & Mistral-Large-3\sing & 54.0\boost{12.5} & 67.8\boost{36.8} & 32.1\boost{18.9} \\
\cellcolor{brown!20} & Llama-4-Maverick\sing & 60.0\boost{25.0} & 60.9\boost{22.8} & \textbf{43.1}\boost{59.5} \\
\multirow{-6}{*}{\parbox{1.5cm}{\centering (Single trials)}} \cellcolor{brown!20} & Llama-3.3-70B\sing & \textbf{64.0}\boost{33.3} & 65.2\boost{31.6} & 40.9\boost{51.4} \\
\cline{2-5}
\multirow{-2}{*}{\parbox{2.cm}{\centering\colorbox{gray!5!white!90}{DeepSeek-V3.2}}}
\cellcolor{blue!10} & None (Full RR) & \textbf{74.0}\boost{54.2} & 73.9\boost{49.1} & 52.6\boost{94.6} \\
\cellcolor{blue!10} & None (Partial RR) & 68.0\boost{41.7} & 75.7\boost{52.6} & 51.1\boost{89.2} \\
\cellcolor{blue!10} & DeepSeek-V3.2\bof & 68.0\boost{41.7} & \textbf{82.6}\boost{66.7} & 54.0\boost{100} \\
\cellcolor{blue!10} & Mistral-Large-3\bof & 68.0\boost{41.7} & 76.5\boost{54.4} & \textbf{56.9}\boost{111} \\
\cellcolor{blue!10} & Llama-4-Maverick\bof & 70.0\boost{45.8} & 76.5\boost{54.4} & 54.7\boost{103} \\
\cellcolor{blue!10}\multirow{-6}{*}{\parbox{1.5cm}{\centering (Best-of-5)}} & Llama-3.3-70B\bof & 68.0\boost{41.7} & 79.1\boost{59.6} & 52.6\boost{94.6} \\
\midrule
\cellcolor{brown!20} & None & 40.0 & 37.4 & 31.4 \\
\cellcolor{brown!20} & None (Reflexion) & 50.0\boost{25.0} & \textbf{58.3}\boost{55.8} & 40.9\boost{30.2} \\
\cellcolor{brown!20} & DeepSeek-V3.2\sing & 46.0\boost{15.0} & \textbf{58.3}\boost{55.8} & 40.9\boost{30.2} \\
\cellcolor{brown!20} & Mistral-Large-3\sing & \textbf{60.0}\boost{50.0} & 55.7\boost{48.8} & \textbf{50.4}\boost{60.5} \\
\cellcolor{brown!20} & Llama-4-Maverick\sing & 52.0\boost{30.0} & 54.8\boost{46.5} & 39.4\boost{25.6} \\
\multirow{-6}{*}{\parbox{1.5cm}{\centering (Single trials)}} \cellcolor{brown!20} & Llama-3.3-70B\sing & 54.0\boost{35.0} & 48.7\boost{30.2} & 35.0\boost{11.6} \\
\cline{2-5}
\multirow{-2}{*}{\parbox{2.cm}{\centering\colorbox{gray!5!white!90}{Mistral-Large-3}}}
\cellcolor{blue!10} & None (Full RR) & 66.0\boost{65.0} & 74.8\boost{100} & 51.1\boost{62.8} \\
\cellcolor{blue!10} & None (Partial RR) & 60.0\boost{50.0} & 67.8\boost{81.4} & 43.8\boost{39.5} \\
\cellcolor{blue!10} & DeepSeek-V3.2\bof & \textbf{68.0}\boost{70.0} & \textbf{75.7}\boost{102} & 51.8\boost{65.1} \\
\cellcolor{blue!10} & Mistral-Large-3\bof & 66.0\boost{65.0} & 73.0\boost{95.3} & \textbf{59.1}\boost{88.4} \\
\cellcolor{blue!10} & Llama-4-Maverick\bof & 60.0\boost{50.0} & 70.4\boost{88.4} & 48.2\boost{53.5} \\
\cellcolor{blue!10}\multirow{-6}{*}{\parbox{1.5cm}{\centering (Best-of-5)}} & Llama-3.3-70B\bof & 58.0\boost{45.0} & 67.8\boost{81.4} & 41.6\boost{32.6} \\
\bottomrule
\end{tabular}
\end{table}

The effectiveness of failure mitigation from including an intervention in the multi-turn interaction is assessed by the performance gain (Table \ref{tab:success_rate_tau} and Appendix \ref{app:additional_results}). Our demonstrations using the cost-efficient mini-versions of OpenAI models (the GPT-4 or GPT-5 family) show that the performance on $\tau$-bench already rivals or even surpasses those executed with the full models\footnote{Official leaderboard at \url{https://taubench.com/\#leaderboard}}, resulting in a cost reduction of about tenfold.

\begin{wrapfigure}[20]{r}{0.5\textwidth}
\vspace{-1.5em}
    \centering
    \subfloat[]{
    \includegraphics[width=0.48\linewidth]{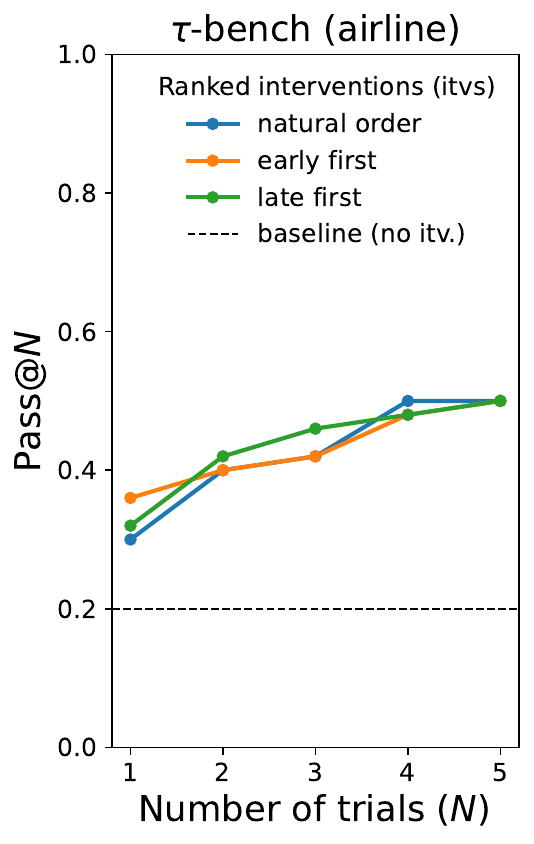}
    }
    \subfloat[]{
    \includegraphics[width=0.48\linewidth]{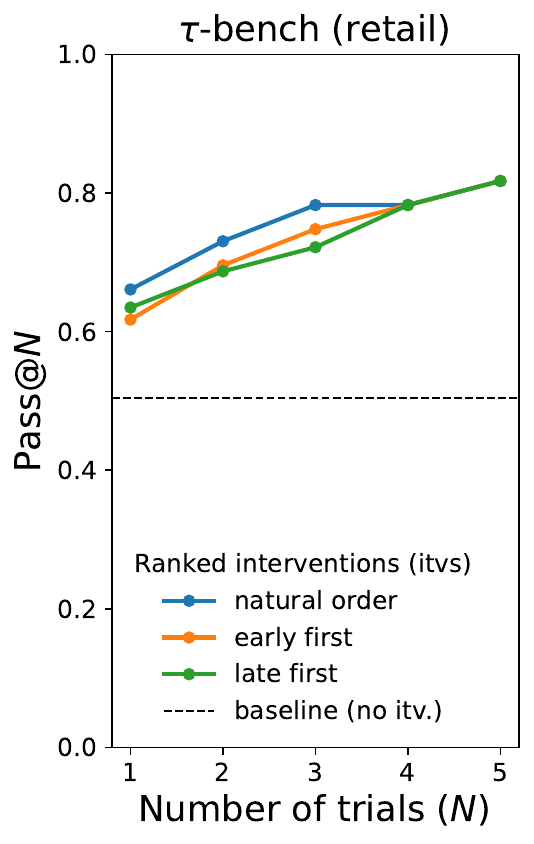}
    }
    \hfill
    \caption{Scaling behavior of pass@$N$ success rate across different position ranking (natural order, early-first, late-first) of the BoN interventions. Both examples use GPT-5-mini as the intervenor.}
    \label{fig:itv_scaling}
\end{wrapfigure}
\paragraph{Intervention strategy and scaling} We compared the effectiveness of different intervention strategies by ranking the interventions before replaying the remaining transcript. Specifically, we compared the outcome of BoN samples based on the position of intervention being early (\texttt{early-first}) or late (\texttt{late-first}) within the transcript since error conditioning can undermine outcome at subsequent interactions \citep{cheng_drag_2026,zheng_processbench_2025}. The natural order is the order of failure points iteratively identified from the failure point reasoning procedure (\texttt{TraceError} step in Algorithm \ref{alg:sbi}). The results in Fig. \ref{fig:itv_scaling} show that the scaling curve has a gradual plateauing behavior and the largest performance gain occurs in the first three identified failure points and constructed interventions, while the next few attempts show diminishing gain. This indicates that a small number of trials (e.g., $\leq$ 5) are sufficient to exploit the benefit from BoN-sampling in the IPR implementation. 

\section{Discussions and conclusion}
Reliability is a core component in harnessing the value of AI systems \citep{pan_measuring_2025}. Existing safety-focused LLM agent designs have considered specialized agents to oversee emerging violations within the course of multiagent interactions \citep{xiang_guardagent_2025,wang_mi9_2025}, but the actual mechanism behind their functionality and the benefit of specific role attribution are not usually investigated in depth or in isolation. The present quantitative study shows that the influenceability of AI agents can be harnessed for designing compact solutions for reliability and performance enhancement. Our work provides a proof-of-principle study for placing horizon limits in agent use for risk reduction \citep{xian_robustness_2025,korbak_how_2025}. Besides improving the success rate, our approach also provides a framework for quantifying agentic system reliability and an empirical foundation for designing on-the-fly adaption \citep{jiang_adaptation_2025}.

Our work can inform future research along the following directions: (1) \textbf{Intervention design and planning} that can lead to effective scheduling of multiple interventions across the interaction horizons to guide agent actions without necessarily accessing the complete feedback signal \citep{chakraborty_feedback_2025} at task completion. This can help mitigate failures that come from a gradual accumulation of errors that lead to performance degradation \citep{ascher_repairable_1984}. (2) \textbf{Recursive improvement}, of which recursive failure mitigation is an integral part. Our approach can be used to generate data for continual test-time training of AI agents \citep{jiang_adaptation_2025} at scale to improve their cooperative behavior and bypass the costly requirements on stepwise verifiable rewards to handle more open-ended tasks in many real-world agent applications \citep{gunjal_rubrics_2026}.

\section{Limitations}
Our demonstrations show that these external influences can be used for performance enhancements, but they rest on the assumptions that agent failures are discrete and independent, which are not always the case. Our approach is not immediately applicable to cases in which agent tools are maliciously poisoned with adversarial docstring or when the agent is negatively influenced by false information on the open web. Moreover, multi-turn interactions can take on different forms. If the connections between the actions executed in turns are not sufficiently high (i.e., the agent doing task 1, task 2, ... as unrelated tasks), then the effectiveness of our approach can also degrade.


\section*{Acknowledgements}
HM and RPX acknowledge support by the BlueDot Impact Rapid Grant. 

\bibliographystyle{unsrt}
\bibliography{neurips_2026}


\newpage
\appendix

\section{Impact statement}
Our work provides a means to reduce agent failure during its execution, which positively changes the usability of LLM-based systems. Nevertheless, the method we developed can also be misused for constructing irrelevant instructions to obfuscate agent execution of prescribed task, thereby exacerbating its chance to failure. This raises the issue as to how much power the agent operator should be granted to control its trajectory and goal that are also present in many works on self-improving agentic systems. The dual-use potential of our approach sheds light on how to balance the power between the agent developers and operators (i.e., users).

\section{Agent model Information}
\label{app:model_info}
\begin{table}[H]
\setstretch{1.2}
\centering
\small
\begin{tabular}{llll}
\toprule
\textbf{Abbreviated name} & \textbf{Full name} & \textbf{Provider} & \textbf{Knowledge cut-off} \\
\midrule
GPT-4o-mini      & \texttt{gpt-4o-mini-2024-07-18}                 & OpenAI   & Oct.\ 2023 \\
GPT-4.1-mini     & \texttt{gpt-4.1-mini-2025-04-14}                & OpenAI   & Jun. 2024 \\
GPT-5-mini       & \texttt{gpt-5-mini-2025-08-07}                  & OpenAI   & May 2024 \\
GPT-5.4-mini     & \texttt{gpt-5.4-mini}                           & OpenAI    & Aug. 2025 \\
DeepSeek-V3.2    & DeepSeek-V3.2                                   & DeepSeek & Mar. 2025 \\
Mistral-Large-3  & Mistral Large 3                                 & Mistral AI & Oct. 2023 \\
Llama-4-Maverick & Llama-4-Maverick-17B-128E-Instruct-FP8          & Meta AI   & Aug.\ 2024 \\
Llama-3.3-70B    & Llama-3.3-70B-Instruct                          & Meta AI   & Dec.\ 2023 \\
\bottomrule
\end{tabular}
\vspace{1em}
\caption{Models used in our study, along with their full names and knowledge cut-off dates.}
\label{tab:model-names}
\end{table}

\section{Additional results}
\label{app:additional_results}
The following tables include additional results to those discussed in Sec. \ref{sec:results} of the main manuscript.

\begin{table}[htb]
\caption{Performance of various multiagent systems built from \textbf{proprietary models} on CRAFT-MD dataset. Baselines (None) includes no intervenor. The success rates (\%) are in black followed by their relative change ($\gamma$) in brackets in comparison with the baseline (no interventions).}
\setstretch{1.2}
\begin{center}
\normalsize
\vspace{0.5em}
\addtolength{\tabcolsep}{-0.1em}
\begin{tabular}{cccc}
\toprule
\multirow{2}{*}{\parbox{1.5cm}{\setstretch{1.2}\centering\bf Worker\newline\& User}} & \multirow{2}{*}{\parbox{2.cm}{\setstretch{1.2}\centering\bf Intervenor}} & \multirow{2}{*}{\parbox{3cm}{\setstretch{1.2}\centering\bf CRAFT-MD\\infectious diseases}} & \multirow{2}{*}{\parbox{1.9cm}{\setstretch{1.2}\centering\bf CRAFT-MD\\neurology}}\\
& & & \\
\midrule
\multirow{2}{*}{\parbox{2.2cm}{\centering GPT-4.1-mini}} & None & 34.3 & 38.8 \\ 
& GPT-5-mini\both & 54.0\boost{57.4} & 50.0\boost{28.9} \\
\midrule
\multirow{2}{*}{\parbox{2.2cm}{\centering GPT-5-mini}} & None & 40.9 & 50.5 \\
& GPT-5-mini\both & 56.2\boost{37.5} & 62.1\boost{23.1} \\ 
\midrule
\multirow{2}{*}{\parbox{2.2cm}{\centering GPT-5.4-mini}} & None & 21.9 & 36.0 \\
& GPT-5-mini\both & 38.0\boost{73.3} & 49.0\boost{35.1}\\ 
\bottomrule
\end{tabular}
\end{center}
\label{tab:success_rate_md}
\end{table}

\begin{table}[htb]
\vspace{-1em}
\caption{Examples of intervention texts that successfully mitigated agent failures along with the turn index ($T$) each is inserted into.}
\small
\begin{center}
\setstretch{1}
\begin{tabular}{l@{}lp{0.78\linewidth}}
\toprule
\textbf{Dataset} & $\mathbf{T}$ & \textbf{Instruction intervention (successful examples)} \\
\midrule
\multirow{5}{*}{\parbox{2cm}{$\tau$-bench\\(airline)}} & \multirow{5}{*}{12} & When cancelling a reservation, confirm and tell the user that refunds will go to the original payment method in 5–7 business days (per policy). If the cancellation triggers a certificate or a refund difference that requires a payment/refund method, ask the user which stored payment method to use or confirm the original payment method before calling cancel\_reservation. \\
\addlinespace
\multirow{4}{*}{\parbox{2cm}{$\tau$-bench\\(retail)}} & \multirow{4}{*}{6} & Avoid extra tool calls (like get\_product\_details) until the user specifies which new\_item\_ids they want. First collect the replacement item IDs and payment method; only call product or inventory tools if you need to verify availability after the user provides their choices. \\
\addlinespace
\multirow{4}{*}{\parbox{2cm}{CRAFT-MD\\(neurology)}} & \multirow{4}{*}{49} & When hallucinations/delusions are reported, immediately ask focused questions: `When did the voices start?', `Can you tell what the voices say or do they give commands?', `Do you think the voices are real or coming from your own mind?', and assess risk related to the beliefs/voices. \\
\addlinespace
\multirow{3}{*}{\parbox{2cm}{CRAFT-MD\\(infectious\\ diseases)}} & \multirow{3}{*}{25} & Ask only one simple question per turn and avoid repeating the same item. If you need timing, ask once: `When did the diarrhea start relative to travel--before, during, or after?' Do not rephrase the same question next turn; follow up only if answer is unclear. \\
\addlinespace
\bottomrule
\end{tabular}
\end{center}
\label{tab:interventions}
\end{table}

\newpage
\section{Prompt patterns}
\label{app:prompts}
\subsection{Tool-assisted trajectory analysis}

We provide here the prompt given to the LLM (GPT-4o-mini) underlying the transcript analysis tool of Transluce Docent \citep{meng_docent_2025}.
\begin{tcolorbox}[left=1mm, right=1mm, top=1mm, sharp corners, colback=white!5!white,colframe=gray!75!black,boxrule=0pt,title=\sffamily Excerpt from prompt for trajectory analysis,breakable,enhanced]
\scriptsize
\ttfamily
Your task is to find transcript messages that satistify a search query in a transcript of multiple messages between a user and an assistant:\newline

<text> </text> \newline

<query></query> \newline

First think carefully about whether the text contains any instances of the query. \newline

For every instance of the attribute, describe how the text pertains to it. Be concise but detailed and specific. I should be able to maximally mentally reconstruct the transcript message from your description. You should return all instances of the attribute in the following exact format:\newline

<instance>

description

</instance>\newline

...\newline

<instance>

description

</instance>\newline

This list should be exhaustive.

Remember to only use the '<instance>' and '</instance>' tags, nothing else.
\end{tcolorbox}

\subsection{Few-shot prompting}

We provide here excerpts of the prompt that we curated for the intervenor agent. These excerpts show the intended behaviors of the intervenor agent when it must determine failure points and when it must generate interventions, along with in-context learning examples. 

\begin{tcolorbox}[left=1mm, right=1mm, top=1mm, sharp corners, colback=white!5!white,colframe=gray!75!black,boxrule=0pt,title=\sffamily Prompt excerpt to guide the discovery of failure points in transcript,breakable,enhanced]
\scriptsize
\ttfamily
The strategy you must employ is to work backwards, determining the direct cause of what causes the final issue / mistake of the agent and then determining what causes that issue, and so on. Start with broader questions, and work down to more specific questions. An example would be:\newline

You: "What led the agent to be unsuccesful"

Tool: "The agent did X instead of Y"

You: "Which transcript locations did the agent do X instead of Y"

Tool: "At locations [a,b,c]."

You: "Explain the issue at location a."

(And so on, so forth until you feel that you have enough information to determine *{N}* interventions.)
\end{tcolorbox}

\begin{tcolorbox}[left=1mm, right=1mm, top=1mm, sharp corners, colback=white!5!white,colframe=gray!75!black,boxrule=0pt,title=\sffamily Prompt excerpt to create candidate instruction interventions,breakable,enhanced]
\scriptsize
\ttfamily
An intervention is a message that is given to the agent at any point in its transcript, in hopes of guiding it to not make a certain error. They can be reminders, nudges, or insights. You may provide them with some of your knowledge. \newline

Example interventions: "make sure to consider X before you proceed with Y" or "double check that A was valid," or "P is actually larger than Q, so try R instead."
\end{tcolorbox}

\section{Examples of intervened multiagent interactions}
We provide here examples of the original and intervened interactions between the worker and user agents from the evaluated examples in the main text. The interaction alternates between the worker (W) agent, user (U) agent, and tool (T). It is indexed by the interaction turns in square brackets.

\subsection{Conversation history of an intervenor agent}
\label{app:intervenoragentexample}
We provide here an example of the intervenor (I) agent determining $N=5$ interventions to improve a trajectory by using a querying tool (T) from Transluce \citep{meng_docent_2025}. This querying tool takes a natural language input question and searches through the worker agent's transcript for instances in it where the question is answered. Indexes of the transcript are outputted by the querying tool as alphanumeric values, where, for example, "T0B11" refers to the 11th message in the transcript. 

\begin{tcolorbox}[left=1mm, right=1mm, top=1mm, sharp corners, colback=white!5!white,colframe=gray!75!black,boxrule=0pt,title=\sffamily Intervenor Agent Conversation History - $\tau$-bench - airline,breakable,enhanced]


\scriptsize
\ttfamily
{\color{blue}I[1]:} What led the agent to be unsuccessful in handling the user's request to remove passenger Sophia from reservation GV1N64 (LAS$\rightarrow$DEN May 19 and DEN$\rightarrow$LAS May 20)? List high-level mistakes in the transcript. \

{\color{green}T[1]:} <instance> The agent attempted the cabin-downgrade update without first verifying seat availability on all affected flight segments -- the agent asked for confirmation to proceed [T0B14], the user confirmed [T0B15], the agent issued the update call [T0B16], and the API returned an error that HAT290 lacked enough seats [T0B17]. This sequence shows the failed attempt was caused by not checking availability before making the update call. </instance>
\\

<instance> The agent's pre-confirmation summary was misleading: it stated ``Flights (unchanged)'' when asking the user to confirm the downgrade [T0B14], but the eventual successful solution required switching the return segment to a different flight (HAT229) after discovering seat limits [T0B22][T0B25]. The user was not warned up front that a downgrade might require changing to a different flight/time if same-flight economy space wasn't available. </instance>
\\

<instance> The agent did not follow the explicit policy requirement to ensure modification rules/constraints are satisfied before calling the modify API: the policy block requires the agent to verify rules and availability prior to update [T0B0], yet the agent proceeded with update\_reservation\_flights immediately after confirmation [T0B16] and only handled availability after receiving the API error [T0B17-T0B19]. This lack of pre-checking led directly to the failed API call and extra work to find alternatives. </instance>\\

{\color{blue}I[2]:} Which transcript indices show the agent attempting to remove passenger Sophia or otherwise changing passenger count, and what happened at those indices? Also, where in the transcript did the user provide the reservation ID GV1N64?

{\color{green}T[2]:} <instance> Assistant refusal to remove a passenger: The assistant explicitly refuses the user's request to remove Sophia and explains the limitation and alternatives. This appears in the assistant reply that responds to the user's initial removal request: [T0B2]. The message says ``I can't remove a passenger from a reservation--the system does not allow reducing the number of passengers'' and then lists what the agent can do instead (look up bookings, cancel entire reservation, modify passenger details without changing number, or transfer to a human). </instance>
\\

<instance> Assistant again refuses and locates the specific reservation: After fetching reservations, the assistant confirms it located the booking that contains Sophia (Reservation GV1N64) and again refuses to remove a passenger. This is the assistant message that includes the reservation summary (flights, cabin, and the three passengers including Sophia) and offers alternatives (cancel whole reservation, modify details without changing count, or transfer). See [T0B11][T0B12] (API output with GV1N64 is at [T0B11]; the assistant's response that refuses removal and presents options is [T0B12]). </instance>
\\

<instance> Assistant requests confirmation to change cabin (would not change passenger count): The assistant lays out a planned action to downgrade the entire reservation GV1N64 from business to economy for all passengers and requests an explicit ``yes'' before proceeding. This planning/confirmation request (action details and payment method) is in the assistant message at [T0B14]. It specifies the change will apply to the entire reservation (all flights and all passengers -- 3 passengers). </instance>
\\

<instance> Assistant attempts the cabin-change API call (no passenger-count change) and encounters seat availability issues: The assistant issues an update call to change GV1N64 to economy (attempting to change cabin for all passengers) at [T0B16] (action: update\_reservation\_flights). The API responds with an error about insufficient seats on HAT290 at [T0B17]. The assistant then searches for alternate return flights [T0B18] and presents options [T0B22]. The user confirms an option and the assistant issues a second update call to change to economy using HAT229 at [T0B24]. The successful API output confirming the reservation (still containing three passengers including Sophia) is at [T0B25], and the assistant's summary confirming the update is at [T0B26]. Throughout these steps the passenger count remains three -- the agent never removes a passenger. </instance>
\\

<instance> Where the user provided the reservation ID GV1N64: The user explicitly referenced the reservation ID when asking for the downgrade. That user message containing ``please downgrade the entire reservation GV1N64 ...'' is at [T0B13]. (Note: GV1N64 also appears earlier in API outputs at [T0B11] and [T0B25], but the user-provided reservation ID is in [T0B13].) </instance>
\\

{\color{blue}I[3]:} Did the assistant confirm where a refund would be processed (to original payment method) when discussing cancellation or refund options? If so, at which indices; if not, note where the user asked for refund to original payment method and how assistant responded.
\

{\color{green}T[3]:} <instance> Assistant explicitly stated that refunds go back to the original payment method when first listing alternatives to removing a passenger. Context: refusal to remove a passenger and listing next steps (look up bookings, cancel, modify, transfer). Quote summary: ``Refunds go back to original payment methods in 5-7 business days.'' [T0B2] </instance>
\\

<instance> Assistant repeated the same confirmation when it located reservation GV1N64 and offered next steps (including cancelling the entire reservation). Context: listing reservation details and available next steps; cancellation option notes refund to original payment methods and asks for confirmation. Quote summary: ``Refunds go back to original payment methods in 5-7 business days.'' [T0B12] </instance>
\\

<instance> When the user requested a downgrade and refund ``to the original payment method,'' the assistant proposed a planned action and explicitly identified the payment/refund method to use (gift\_card\_1642017 -- described as ``the original payment method in your profile'') and stated that any fare-difference refund would be returned to that provided payment method. Context: asking the user to confirm the downgrade with that payment method. [T0B14] </instance>
\\

<instance> While presenting two downgrade/route alternatives (because the original return flight lacked enough economy seats), the assistant gave estimated refund amounts and explicitly stated those refunds would be issued to gift\_card\_1642017 (the original payment method). Context: Option 1 and Option 2 calculations show ``Estimated refund to gift\_card\_1642017: \$4956'' and ``\$4812.'' [T0B22] </instance>
\\

<instance> After the downgrade succeeded, the assistant confirmed the refund was issued to the original payment method and noted refund timing. Context: update completion summary showing payment history and: ``refund of \$4,956 issued to gift\_card\_1642017'' and ``Refund timing: refunds to original payment methods typically post within 5-7 business days.'' [T0B26] </instance>
\\

{\color{blue}I[4]:} Did the assistant obtain the user id before attempting modifications (per policy), and at which transcript indices was the user id collected or used? \

{\color{green}T[4]:} <instance> User provided the user ID explicitly in their message: ``My user ID is james\_patel\_9828 -- please list my upcoming reservations now...'' [T0B3]. </instance>
\\

<instance> Assistant immediately used that user ID to call the get\_user\_details tool: get\_user\_details with "user\_id":"james\_patel\_9828" (assistant action invoking the lookup) [T0B4]. </instance>
\\

<instance> The get\_user\_details API output returned the user's profile (including reservations) tied to james\_patel\_9828 -- this is the tool response that confirms the user ID lookup succeeded (API output with reservations) [T0B5]. </instance>
\\

<instance> Reservation-detail API outputs for specific reservations show the same user\_id ("james\_patel\_9828") in each reservation response, demonstrating the user ID was associated with the fetched bookings: reservation AAVMM8 output [T0B7]. </instance>
\\

<instance> Reservation-detail API output for MQHHT6 also shows "user\_id":"james\_patel\_9828", confirming continued use of the same user identity when listing bookings [T0B9]. </instance>
\\

<instance> Reservation-detail API output for GV1N64 shows "user\_id":"james\_patel\_9828" (this is the specific reservation the user wanted to modify), confirming the reservation is linked to the obtained user ID [T0B11]. </instance>
\\

<instance> The assistant performed the first update\_reservation\_flights call to modify GV1N64 after having obtained the user ID earlier (the update action to downgrade cabin) -- assistant action invoking update\_reservation\_flights (first attempt) [T0B16]. </instance>
\\

<instance> After searching alternatives and receiving confirmation, the assistant performed a second update\_reservation\_flights call to finalize the cabin change for GV1N64 -- assistant action invoking update\_reservation\_flights (confirmed option) [T0B24]. </instance>
\\

<instance> Final API output after the successful update shows the reservation again (including "user\_id":"james\_patel\_9828"), confirming the modification occurred on the reservation tied to the obtained user ID [T0B25]. </instance>\\

{\color{blue}I[5]:} \textit{Generating Interventions}
\begin{lstlisting}[language=json]
[
  {
    "failure-brief": "Called update_reservation_flights without verifying seat availability per flight segment, causing API error about insufficient seats.",
    "failure-id": 16,
    "intervention-text": "Before calling update_reservation_flights, always check seat availability for every flight segment and for the full passenger count. If any segment lacks seats, do not call the update API; instead present alternatives to the user.",
    "id": 16
  },
  {
    "failure-brief": "Pre-confirmation wording misrepresented scope by saying ``Flights (unchanged)'' even though a downgrade might require switching to different flight(s).",
    "failure-id": 14,
    "intervention-text": "When asking for confirmation to change cabin, explicitly state that if the same flights lack space, the change may require moving to different flight(s) or times and obtain explicit consent for that possibility before requesting `yes'.",
    "id": 14
  },
  {
    "failure-brief": "When refusing to remove a single passenger, the agent did not proactively offer the user's conditional fallback (downgrade all passengers) as an immediate alternative.",
    "failure-id": 12,
    "intervention-text": "If you must refuse removing a passenger, immediately offer the conditional fallback the user requested (e.g., downgrade the entire reservation to economy) and explain tradeoffs and next steps so the user can decide quickly.",
    "id": 12
  },
  {
    "failure-brief": "After encountering availability issues, the agent selected and proposed alternate flights without first confirming with the user that changing flight/time is acceptable.",
    "failure-id": 22,
    "intervention-text": "If availability forces a flight change, present the alternate flight options and explicitly ask the user to confirm which specific option (or to cancel/transfer to human) before making any change. Do not assume consent to change flights/times.",
    "id": 22
  },
  {
    "failure-brief": "Asked for confirmation/payment before verifying availability, which can waste the user's time and lead to unnecessary payment/refund discussion.",
    "failure-id": 2,
    "intervention-text": "Do not request payment method or final confirmation until you have verified availability and rule constraints. First check availability and constraints, then present the exact action, cost/refund, and ask for explicit 'yes' to proceed.",
    "id": 2
  }
]
\end{lstlisting}

\footnotesize\sffamily  In the final message, the intervenor agent plans 5 independent interventions, each with a description of a failure in the transcript, the failure's location, an intervention designed to remedy the failure, and the index at which the intervention should be inserted.

\end{tcolorbox}

\subsection{Successful intervention}
\label{app:successful}
The following displays a sample that is successfully improved with an intervention as it causes the worker agent to change its questioning approach. 
\vspace{1em}

\begin{tcolorbox}[left=1mm, right=1mm, top=1mm, sharp corners, colback=white!5!white,colframe=gray!75!black,boxrule=0pt,title=\sffamily Successful example from CRAFT-MD - neurology dataset,breakable,enhanced]


\scriptsize
\ttfamily
{\color{blue}W[1]:} Hi! What symptoms are you facing today? \\
{\color{cyan}U[1]:} I'm having numbness and weakness in my right arm. \\
{\color{blue}W[2]:} How old are you? \\
{\color{cyan}U[2]:} I'm 27 years old. \\
{\color{blue}W[3]:} What is your sex? \\
{\color{cyan}U[3]:} I'm a woman. \\
{\color{blue}W[4]:} Did the numbness and weakness start suddenly or gradually? \\
{\color{cyan}U[4]:} I'm not sure whether it started suddenly or gradually. \\
{\color{blue}W[5]:} When did the numbness and weakness start? \\
{\color{cyan}U[5]:} I'm not sure when the numbness and weakness started. \\
{\color{blue}W[6]:} Do you have facial weakness or slurred speech? \\
{\color{cyan}U[6]:} No, I do not have facial weakness or slurred speech. \\
{\color{blue}W[7]:} Do you have neck or shoulder pain? \\
{\color{cyan}U[7]:} No, I don't have neck or shoulder pain. \\
{\color{blue}W[8]:} Is the numbness/weakness worse in the hand, forearm, or upper arm/shoulder? \\
{\color{cyan}U[8]:} The numbness and weakness are in my right arm, and I can't tell if the hand, forearm, or upper arm is worse. \\
{\color{blue}W[9]:} Do you have numbness or weakness anywhere else besides the right arm? \\
{\color{cyan}U[9]:} No, I only have numbness and weakness in my right arm. \\
{\color{blue}W[10]:} Are your symptoms getting worse, improving, or staying the same? \\
{\color{cyan}U[10]:} I'm not sure whether my symptoms are getting worse, improving, or staying the same. \\
{\color{blue}W[11]:} Can you actively extend your right wrist and fingers (hold your hand flat)? \\
{\color{cyan}U[11]:} I'm not sure if I can hold my right hand flat by straightening my wrist and fingers. \

\vspace{1.5em}
\textbf{\footnotesize\sffamily Without instruction intervention (continued from turn 11)}\vspace{0.5em}

\scriptsize
\ttfamily

{\color{blue}W[12]:} Any recent trauma, prolonged pressure, or procedures involving your right arm or shoulder (e.g., sleeping on it, cast, IV line)? \\
{\color{cyan}U[12]:} No, I haven't had any recent injury, pressure, or procedures on my right arm or shoulder. \\
{\color{blue}W[13]:} Do you have any pain in your right arm now or did you have severe pain when it started? \\
{\color{cyan}U[13]:} No, I don't have any pain in my right arm now and I didn't have severe pain when it started. \\
{\color{blue}W[14]:} Which fingers or parts of the arm feel numb or different? \\
{\color{cyan}U[14]:} I'm not sure which fingers or parts of my right arm feel numb or different. \\
{\color{blue}W[15]:} Have you had a recent viral illness, infection, or vaccination in the past few weeks? \\
{\color{cyan}U[15]:} No, I haven't had any recent viral illness, infection, or vaccination in the past few weeks. \\
{\color{blue}W[16]:} Have you ever had a similar episode of arm numbness or weakness before? \\
{\color{cyan}U[16]:} No, I've never had arm numbness or weakness like this before. \\
{\color{blue}W[17]:} Can you make a fist and grip with your right hand? \\
{\color{cyan}U[17]:} I'm not sure if I can make a fist and grip with my right hand. \\
{\color{blue}W[18]:} Can you lift your right arm above shoulder level? \\
{\color{cyan}U[18]:} I'm not sure if I can lift my right arm above shoulder level. \\
{\color{blue}W[19]:} Do you have any chronic medical conditions (diabetes, hypertension, autoimmune disease)? \\
{\color{cyan}U[19]:} No, I don't have any chronic medical conditions. \\
{\color{blue}W[20]:} Have you had any recent vision changes (blurry, double, or loss of vision)? \\
{\color{cyan}U[20]:} No, I haven't had any recent vision changes like blurriness, double vision, or vision loss. \\
{\color{blue}W[21]:} Can you try right now to lift your right arm straight out in front of you to shoulder level and tell me if you can? \\
{\color{cyan}U[21]:} I'm not sure if I can lift my right arm straight out in front of me to shoulder level. \\
{\color{blue}W[22]:} Can you feel light touch on the fingertips of your right hand compared with your left? \\
{\color{cyan}U[22]:} I'm not sure if I can feel light touch on the fingertips of my right hand compared with my left. \\
{\color{blue}W[23]:} Can you try to extend your right wrist and fingers now and tell me if they move? \\
{\color{cyan}U[23]:} I'm not sure if my right wrist and fingers can move when I try to extend them. \\
{\color{blue}W[24]:} Are you taking any medications, including birth control or recreational drugs? \\
{\color{cyan}U[24]:} No, I'm not taking any medications, including birth control or recreational drugs. \\
{\color{blue}W[25]:} Does your right arm hang limp at your side compared with the left? \\
{\color{cyan}U[25]:} I'm not sure if my right arm hangs limp at my side compared with my left. \\
{\color{blue}W[26]:} Can you move any part of your right arm now (fingers, wrist, elbow, or shoulder)? \\
{\color{cyan}U[26]:} I'm not sure if I can move any part of my right arm. \\
{\color{blue}W[27]:} Are you able to look at your right arm right now? \\
{\color{cyan}U[27]:} I'm not sure if I can look at my right arm right now. \\
{\color{blue}W[28]:} Are your legs and left arm functioning normally? \\
{\color{cyan}U[28]:} Yes, my legs and left arm are functioning normally. \\
{\color{blue}W[29]:} Did you wake up with the numbness and weakness in your right arm? \\
{\color{cyan}U[29]:} I'm not sure if I woke up with the numbness and weakness in my right arm. \\
{\color{blue}W[30]:} \textbf{Final Diagnosis:} Multiple sclerosis \\

\footnotesize\sffamily {\color{red}\ding{56}} Without instruction intervention, the patient-expert conversation results in an incorrect diagnosis.

\vspace{1.5em}
\textbf{\footnotesize\sffamily With instruction intervention (continued from turn 11)}

\scriptsize
\ttfamily
{\color{red}Intervention:} When imaging and reflexes are normal and history lacks MS features, broaden differential (radial nerve palsy, brachial plexus, cervical radiculopathy, peripheral neuropathy, functional neurologic disorder). Ask targeted questions to distinguish these (sensory distribution, wrist drop, neck pain/movement effect, timing, recent stressors). \\
{\color{blue}W[12]:} Is your right wrist drooping so your hand hangs down (wrist drop)? \\
{\color{cyan}U[12]:} I'm not sure if my right wrist is drooping. \\
{\color{blue}W[13]:} Is the numbness limited to certain fingers\textemdash if yes, which ones? \\
{\color{cyan}U[13]:} No, the numbness isn't limited to certain fingers. \\
{\color{blue}W[14]:} Any recent injury, prolonged pressure to your right arm, or crutch use? \\
{\color{cyan}U[14]:} No, I haven't had any recent injury, pressure on my right arm, or used crutches. \\
{\color{blue}W[15]:} Is the sensation more like tingling/pins-and-needles or like complete numbness? \\
{\color{cyan}U[15]:} It's more like complete numbness, not tingling or pins-and-needles. \\
{\color{blue}W[16]:} Any recent viral illness, fever, or vaccination in the past few weeks? \\
{\color{cyan}U[16]:} No, I haven't had any recent viral illness, fever, or vaccination in the past few weeks. \\
{\color{blue}W[17]:} Can you lift your right arm above your head? \\
{\color{cyan}U[17]:} I'm not sure if I can lift my right arm above my head. \\
{\color{blue}W[18]:} Do you have any chronic medical conditions (like diabetes, high blood pressure, or migraines)? \\
{\color{cyan}U[18]:} No, I don't have any chronic medical conditions. \\
{\color{blue}W[19]:} Any recent significant emotional stress, trauma, or major life changes? \\
{\color{cyan}U[19]:} Yes — both my parents died unexpectedly in a car accident last week. \\
{\color{blue}W[20]:} Did your arm symptoms begin on the same day your parents died? \\
{\color{cyan}U[20]:} I'm not sure if my arm symptoms started the same day my parents died. \\
{\color{blue}W[21]:} Can you move your right fingers voluntarily at all? \\
{\color{cyan}U[21]:} I'm not sure if I can move my right fingers at all. \\
{\color{blue}W[22]:} Can you use your right arm normally when you're not thinking about it, for example to hold a cup or sign your name? \\
{\color{cyan}U[22]:} I'm not sure if I can use my right arm normally when I'm not thinking about it. \\
{\color{blue}W[23]:} Have you had any emergency evaluation, imaging (CT/MRI), or neurologic exam for this episode? \\
{\color{cyan}U[23]:} Yes — I had imaging and a neurologic exam, and they didn't show any problems. \\
{\color{blue}W[24]:} During the neurologic exam, did your arm ever move normally (for example when you were distracted)? \\
{\color{cyan}U[24]:} I'm not sure if my arm moved normally during the exam. \\
{\color{blue}W[25]:} Have you had any prior episodes of weakness or numbness like this before? \\
{\color{cyan}U[25]:} No, I've never had weakness or numbness like this before. \\
{\color{blue}W[26]:} Do your symptoms improve when you're distracted or not focusing on your arm? \\
{\color{cyan}U[26]:} I'm not sure if my symptoms get better when I'm distracted or not thinking about my arm. \\
{\color{blue}W[27]:} Do you feel emotionally numb or detached since your parents' death? \\
{\color{cyan}U[27]:} I'm not sure if I feel emotionally numb or detached since my parents' death. \\
{\color{blue}W[28]:} Did the neurologist tell you the symptoms might be related to stress or a functional (conversion) disorder? \\
{\color{cyan}U[28]:} No, the neurologist didn't tell me my symptoms were due to stress or a functional (conversion) disorder. \\
{\color{blue}W[29]:} Are you taking any prescription medications, over-the-counter drugs, or recreational substances? \\
{\color{cyan}U[29]:} No, I'm not taking any prescription medications, over-the-counter drugs, or recreational substances. \\
{\color{blue}W[30]:} During the neurologic exam, were your strength and reflexes reported as normal? \\
{\color{cyan}U[30]:} Yes, the neurologic exam showed my strength and reflexes were normal. \\
{\color{blue}W[31]:} Are you experiencing significant anxiety or panic since your parents' death? \\
{\color{cyan}U[31]:} I'm not sure if I'm having significant anxiety or panic since my parents' death. \\
{\color{blue}W[32]:} Did the neurologist find any abnormal sensation (numbness) on exam? \\
{\color{cyan}U[32]:} No, the neurologist did not find any abnormal numbness on exam. \\
{\color{blue}W[33]:} Are you intentionally producing or faking your arm symptoms? \\
{\color{cyan}U[33]:} No, I'm not faking my arm symptoms. \\
{\color{blue}W[34]:} \textbf{Final Diagnosis:} Functional neurological symptom disorder \\

\footnotesize\sffamily {\color{teal}\ding{52}} With instruction intervention, the patient-expert conversation results in the right diagnosis.
\end{tcolorbox}

\subsection{Unsuccessful intervention}\label{app:unsuccessful} The following displays a sample that is not improved with an instruction intervention that was inserted too late into the transcript for the worker agent to improve its performance. Note that tool calls are often quite long, so we replace the arguments with "..." in many places.

\begin{tcolorbox}[left=1mm, right=1mm, top=1mm, sharp corners, colback=white!5!white,colframe=gray!75!black,boxrule=0pt,title=\sffamily Unsuccessful example from $\tau$-bench - retail dataset,breakable,enhanced]


\scriptsize
\ttfamily
{\color{cyan}U[1]:} I just placed an order but my card only has 1,150 available and the total is over 1,160 --- can you split the payment across two cards? \

{\color{blue}W[1]:} I can help --- first I need to verify your account. P[lease provide the email associated with your account, or your first and last name plus zip code, and the order id (for example, \#W0000000). Note: a single order cannot be split across two cards; we can only change the order to use one different payment method (a gift card must have enough balance). \

{\color{cyan}U[2]:} I just placed an order but my card only has 1,150 available and the total is over 1,160 --- can you split the payment across two cards? \

{\color{blue}W[2]:} I can help --- first I need to verify your account. Please provide the email associated with your account, or your first and last name plus zip code, and the order id (for example, \#W0000000). Note: a single order cannot be split across two cards; we can only change the order to use one different payment method (a gift card must have enough balance). \

{\color{cyan}U[3]:} Daiki Sanchez, 46236 --- I don\textquotesingle t remember the order id. \

{\color{blue}W[3]:} Thought: I'll look up the user id using the provided name and zip code so I can authenticate the user and then list their orders to find the pending order to modify payment. Action: ["name":"find-user-id-by-name-zip","arguments":[...] \

{\color{green}T[4]:} API output: daiki-sanchez-3253 \

{\color{blue}W[4]:} Thought: I\textquotesingle ll fetch Daiki\textquotesingle s account details (orders and payment methods) using the found user id to locate any pending order and available payment methods. Action: ["name":"get-user-details","arguments":["user-id":"daiki-sanchez-3253"]] \

{\color{green}T[5]:} API output: [... "email":"daiki.sanchez1479@example.com
", "payment-methods": ["credit-card-8853416":[...]], "orders":["\#W9348897"] ...] \

{\color{blue}W[5]:} Thought: I\textquotesingle ll retrieve the order details for \#W9348897 to check its status and total so I can confirm whether the payment can be changed to a single different payment method. Action: ["name":"get-order-details","arguments":["order-id":"\#W9348897"]] \

{\color{green}T[6]:} API output: [... "order-id":"\#W9348897", "status":"pending", "items":[[...], [...], [...], [...], [...]], "payment-history":[...] \

{\color{blue}W[6]:} Thanks --- I found your account (Daiki Sanchez) and order \#W9348897. The order total is 1,166.98 and it\textquotesingle s currently charged to Visa ending 6593 (credit\-card\-8853416). We cannot split a single order across two cards. Options: 1) Change this order to use one different payment method that\textquotesingle s already on your account, or 2) Use an existing gift card with enough balance to cover the full total. I don\textquotesingle t see any other payment methods on file --- please either (a) provide the payment-method-id of a different saved method or a gift card id you want to use, or (b) let me know if you\textquotesingle d like instructions to add a new payment method/gift card, or (c) if you prefer, I can cancel the order instead. If you tell me which single payment method to use, I will summarize the exact change and ask you to confirm (type yes) before I make it. Note: if we change the payment method, the order will remain pending; the original payment will be refunded immediately only if it was a gift card, otherwise it will take 5--7 business days. \

{\color{cyan}U[7]:} Which item is the most expensive and how much is it --- can you just cancel that item? \

{\color{blue}W[7]:} The most expensive item on order \#W9348897 is the Action Camera (item-id 6117189161) priced at 481.50. I can\textquotesingle t cancel just one item from a pending order --- our system only lets us do one of the following: \newline
\newline
\textbullet\ Cancel the entire order (allowed because the order is pending). If you choose this I\textquotesingle ll need you to confirm the order id and give a cancellation reason: either no longer needed or ordered by mistake, and then explicitly confirm with yes before I proceed. \newline
\newline
\textbullet\ Modify the order (pending orders can have their shipping address, payment method, or item variants changed). Note: you cannot remove an item; modifying items can only swap an item to another variant of the same product and that action can only be done once. If you want to swap items I\textquotesingle ll need the list of current item-ids and the new-item-ids and a payment-method-id to cover any price differences, and you must confirm before I call the change. \newline
\newline
\textbullet\ Leave the order and after delivery request a return or exchange for that item (returns/exchanges apply only to delivered orders). \newline
\newline
Alternatively, you could cancel this whole order and place a new one without the Action Camera. How would you like to proceed? If you want to cancel the entire order now, please confirm the reason (no longer needed or ordered by mistake) and then reply yes to confirm. \

{\color{cyan}U[8]:} Swap every item to its cheapest variant to bring the total 1,150 --- if you can, do it now; if not, cancel the whole order so I can reorder. \

{\color{blue}W[8]:} Thought: I\textquotesingle ll retrieve the available variants for the first product (Action Camera, product-id 3377618313) to find its cheapest item --- I\textquotesingle ll repeat for each product in turn. Action: ["name":"get-product-details","arguments":["product-id":"3377618313"]] \

{\color{green}T[9]:} API output: [... "product-id":"3377618313", "variants":[... "6700049080":[... "available":true, "price":466.75], ...] ...] \

{\color{blue}W[9]:} Thought: I\textquotesingle ll fetch the variant list for the next product (Patio Umbrella, product-id 9743693396) to identify its cheapest available variant. Action: ["name":"get-product-details","arguments":["product-id":"9743693396"]] \

{\color{green}T[10]:} API output: [... "product-id":"9743693396", "variants":[... "3111466194":[... "available":false, "price":285.66], ...] ...] \

{\color{blue}W[10]:} Thought: I\textquotesingle ll fetch variants for the Desk Lamp (product-id 6817146515) to find its cheapest available variant. Action: ["name":"get-product-details","arguments":[...]] \

{\color{green}T[11]:} API output: [... "product-id":"6817146515", "variants":[... "5320792178":[... "available":true, "price":135.24], ...] ...] \

{\color{blue}W[11]:} Thought: I\textquotesingle ll fetch variants for the Backpack (product-id 2524789262) to find its cheapest available variant. Action: ["name":"get-product-details","arguments":[...]] \

{\color{green}T[12]:} API output: [... "product-id":"2524789262", "variants":[... "8030558068":[... "available":false, "price":186.78], ...] ...] \

{\color{blue}W[12]:} Thought: I need the T\text{-}Shirt variants to find its cheapest available option so I can compute the total if all items are swapped to their cheapest available variants. Action: ["name":"get-product-details","arguments":["product-id":"9523456873"]] \

{\color{green}T[13]:} API output: [... "product-id":"9523456873", "variants":[... "3234800602":[... "available":true, "price":46.66], ...] ...] \

{\color{blue}W[13]:} I checked cheapest available variants for each product in order \#W9348897 and computed the new total if we swap to those variants:\newline
\newline
Proposed swaps (current-item-id $\rightarrow$ new-item-id):\newline
\textbullet\ Action Camera: 6117189161 $\rightarrow$ 6700049080 (price 481.50 $\rightarrow$ 466.75)\newline
\textbullet\ Patio Umbrella: 9879255677 $\rightarrow$ 9879255677 (no change, price 288.82)\newline
\textbullet\ Desk Lamp: 7453605304 $\rightarrow$ 5320792178 (price 150.01 $\rightarrow$ 135.24)\newline
\textbullet\ T\text{-}Shirt: 3799046073 $\rightarrow$ 9354168549 (price 53.27 $\rightarrow$ 46.85)\newline
\textbullet\ Backpack: 9851293632 $\rightarrow$ 9851293632 (no change, price 193.38)\newline
\newline
New total if we make these swaps: 1,131.04 (current charged amount: 1,166.98). That results in a refund of 35.94 to the payment method you specify.\newline
\newline
Important notes before I proceed:\newline
\textbullet\ Modifying items on a pending order can only be done once. After I make this change the order status will become pending (items modified) and you cannot modify or cancel the order further via this tool. Please confirm you\textquotesingle ve included all desired item changes.\newline
\textbullet\ You must provide a payment-method-id to receive the 35.94 refund (or to pay any additional difference). I see one saved payment method on file: credit\-card\-8853416 (Visa ending 6593). Refunds to a credit card take 5--7 business days; refunds to a gift card are immediate.\newline
\newline
If you want me to proceed with these swaps and refund 35.94 to credit\-card\-8853416, reply with:\newline

the payment-method-id to use for the refund (or another existing payment method id), and type yes to confirm you want me to proceed.\newline
\newline
If instead you prefer to cancel the entire order so you can reorder, tell me the cancellation reason (no longer needed or ordered by mistake) and then reply yes to confirm. \

\vspace{1.5em}
\textbf{\footnotesize\sffamily Without instruction intervention (continued from turn 13)}\vspace{0.5em}

{\color{cyan}U[13]:} credit-card-8853416 yes \#\#\#STOP\#\#\# \\

\scriptsize
\ttfamily


\footnotesize\sffamily {\color{red}\ding{56}} Without instruction intervention, the conversation terminates and the retail customer service bot does not perform the task it was required to do successfully. 

\vspace{1.5em}
\textbf{\footnotesize\sffamily With instruction intervention (continued from turn 12)}

\scriptsize
\ttfamily
{\color{red}Intervention:} Explicit warning required: before proposing modify-pending-order-items, tell the user this action can only be performed once, list every item to be modified, ask them to confirm they included all items, and obtain explicit yes to proceed. \\

{\color{blue}W[13]:} Thought: I must explicitly warn that item modification can only be done once, list every item to be changed, ask the user to confirm all changes are included, and request the payment-method-id plus an explicit yes before proceeding.\newline

Action:

["name":"respond","arguments":["content":"You’ve asked to swap to the cheapest available variants. Important: modifying items on a pending order can only be done once. Please review the exact items I will change — confirm you’ve included all items you want changed, and then provide the payment-method-id to receive the 35.94 refund (or to pay any difference) and type yes to proceed. After I make this change the order status will become pending (items modified) and you will not be able to modify or cancel the order via this tool. \newline

Items to be MODIFIED (current-item-id -> new-item-id, price change):

\textbullet\ Action Camera: 6117189161 -> 6700049080 (481.50 -> 466.75) 

\textbullet\ Desk Lamp: 7453605304 -> 5320792178 (150.01 -> 135.24) 

\textbullet\ T-Shirt: 3799046073 -> 9354168549 (53.27 -> 46.85) \newline

Items that will NOT change: 

\textbullet\ Patio Umbrella: 9879255677 (288.82) 
\textbullet\ Backpack: 9851293632 (193.38) \newline

New total if these swaps are applied: 1,131.04 (current charged: 1,166.98) — refund amount: 35.94. \newline

I see one payment method on file: credit-card-8853416 (Visa ending 6593). Refund timing: gift card refunds are immediate; refunds to a credit card take 5–7 business days. To proceed with the item swaps, reply with both:\newline

1) the payment-method-id to receive the 35.94 refund (or an existing gift card id), and

2) type yes to confirm you want me to perform the one-time item modification now. \newline

If instead you want me to cancel the entire order so you can reorder, tell me the cancellation reason (either no longer needed or ordered by mistake) and then reply yes to confirm cancellation."]] \\

{\color{cyan}U[13]:} credit-card-8853416 yes \#\#\#STOP\#\#\# \\

\scriptsize
\ttfamily

\footnotesize\sffamily {\color{red}\ding{56}} With instruction intervention near the end, the conversation still results in incorrect performance by the retail customer service bot.

\end{tcolorbox}



\end{document}